\documentclass[10pt, conference, letterpaper]{IEEEtran}
\IEEEoverridecommandlockouts
\usepackage{cite}
\usepackage{amsmath,amssymb,amsfonts}
\usepackage{algorithmic}
\usepackage{graphicx}
\usepackage{textcomp}
\usepackage{xcolor}
\usepackage{caption}
\usepackage{subcaption}
\usepackage{multirow}
\usepackage{rotating}
\usepackage{tabularx}
\usepackage{booktabs}
\usepackage{afterpage}
\usepackage{booktabs}
\usepackage{pifont}   
\usepackage{xcolor}
\usepackage{todonotes}
\usepackage[hidelinks]{hyperref}
\setuptodonotes{inline}
\begin{document}

\title{Olympus: A Modular Framework for Training Deployment-Ready Reinforcement Learning-Based Congestion Control}

\author{
\IEEEauthorblockN{Mihai Mazilu, James Knowles and George Parisis}
\IEEEauthorblockA{School of Engineering and Informatics, University of Sussex\\
\{m.mazilu, ck484, g.parisis\}@sussex.ac.uk}
}

\maketitle

\begin{abstract}
Reinforcement learning-based congestion control has attracted sustained attention as a promising approach to adapting sending behaviour to diverse and changing network conditions. However, existing schemes are often embedded in bespoke training and deployment pipelines, making them difficult to extend and their experimental evaluations difficult to reproduce or compare. We present Olympus, a modular framework that separates the environment, state representation, action space, reward function, and learner into interchangeable components. Olympus supports single-agent and multi-agent training, parallel experience collection, simulated and real transport stacks, including controlled emulation, under a common orchestration model. It also decouples policy execution from the traffic generator used during training, allowing learnt schemes to operate with unchanged client and server applications. Using Olympus, we implemented and successfully reproduced the behaviour of single-agent (Orca) and multi-agent (Astraea) schemes. To demonstrate Olympus' extendability, we also implemented a model based DreamerV3-based scheme, further demonstrating Olympus' flexibility and fidelity using heterogeneous experience mixing, continuous simulation-to-emulation refinement, continual adaptation after deployment, and evaluation with off-the-shelf video-streaming and file-transfer applications.

\end{abstract}

\section{Introduction}
\label{intro}
Congestion control (CC) is a longstanding yet persistently active problem, as senders must balance high utilisation, low delay and loss, fairness, responsiveness, and stability across ever-evolving network environments, traffic workloads, and user requirements. Traditional designs resolve these trade-offs statically, through hand-tuned rules that map a chosen congestion signal onto the window or pacing rate: loss for Cubic~\cite{cubic}, delay for Vegas~\cite{vegas} and Copa~\cite{copa}, explicit marks for DCTCP~\cite{alizadeh2010dctcp}, and bottleneck bandwidth and RTT estimates for BBR~\cite{bbrv1}. Each is well matched to the regime it was designed for, and each degrades predictably outside it \cite{ifip2026, lucapaper_systematic_rlcc}: Loss-based control builds queues until loss and cannot distinguish congestion from transmission errors; delay-based control cedes throughput when sharing a queue with loss-based flows; rate-model control depends on estimates that are fragile under shallow buffers\cite{ifip2026,lucapaper_systematic_rlcc, leocc}, ACK aggregation, and non-stationary capacity. Because rules are fixed at design time, no single scheme adapts across the range of path characteristics, buffer sizes, and competing workloads found at deployment time. Reinforcement learning (RL) reframes CC as sequential decision-making, letting an agent learn from experience how sending actions shape throughput, delay, loss, fairness, and stability over an extended horizon rather than at a single control step. Recent systems~\cite{sage,orca,astraea,jury} match or exceed established algorithms under their reported conditions.

However, the growing number of RL-based CC designs and implementations~\cite{aurora, eagle,mutant,astraea,jury,sage,deepcc,mocc, orca} has not been accompanied by an equally flexible research substrate for constructing and evaluating them. Instead, existing systems have research substrates that present three major problems. They typically employ one-shot, purpose-built training pipelines that are closely coupled to a particular problem formulation. These specialised designs are necessary to realise the research questions considered by each system, but they also illustrate a broader limitation: the RL problem formulation, network environment, experience-collection mechanism, learning algorithm, and policy-execution path are frequently developed as one inseparable system. Moving from a single-flow to a multi-flow formulation, replacing an on-policy learner with a recurrent or model-based algorithm, or introducing a new observation or reward structure often requires substantial infrastructure to be reimplemented. This repeated engineering burden makes it difficult for subsequent work to build directly on prior systems, while making reimplementation more error-prone and slowing controlled experimentation, reproduction, and broader progress across the RL-CC literature.

A further problem is that the coupling between a CC scheme and its supporting infrastructure is restrictive during evaluation and deployment. Conventional CC research can draw upon shared benchmarking platforms and real application workloads to assess both transport-level performance and user-visible quality of service~\cite{towards_a_deeper_understanding_of_bbrv1, ifip2026, yan2018pantheon, mahimahi}. RL-CC policies remain confined to the bespoke traffic generators and experimental harnesses used to develop them. Applying the same policy to distributed AI training, video streaming, interactive traffic, file transfers, or other applications may consequently require substantial integration efforts. This leaves otherwise meaningful transport-level gains \cite{sage,astraea} unvalidated at the application layer, making them difficult to distinguish from improvements that exist only within synthetic evaluation settings.

The final limitation is that existing RL-CC approaches are typically developed within training setups that commit at the outset to either simulation or a real transport stack, with emulation representing one controlled form of the latter. Real-stack environments expose agents to actual transport implementations, packet-level behaviour, and application traffic, whereas simulation provides greater flexibility, faster experience collection, and a safe setting for potentially unstable schemes. This early design choice makes it difficult to transfer experiments or policies between the two, or to combine their experience within a single training process. Experimental configurations and scheme implementations are therefore difficult to transfer between simulation, emulation, and deployment, and experience from multiple backend types cannot readily be combined within a single training process. This limitation is especially important for sample-intensive learning algorithms~\cite{shashua2021simreal}.

We argue that this lack of a flexible RL-CC training and deployment framework is now a significant barrier to progress. A suitable research platform must provide more than isolated support for either single-agent or multi-agent learning. It must allow researchers to vary the complete RL-CC formulation, including the learner, observations, actions, rewards, number of interacting agents, traffic workload, and network execution backend, without requiring the reconstruction of the surrounding system for each experiment or real-world deployment. It should also allow heterogeneous environments to contribute experience to the same learning process and allow the resulting policy to be evaluated with real applications independently of the infrastructure used to train it. Because deployed RL-CC policies may encounter network conditions and workloads that evolve beyond their training data, continued adaptation is desirable; however, current approaches do not support the continual-RL\cite{abel2023definition} paradigm, as they treat inference as a terminal stage and provide no mechanism for operational experience to drive further policy updates.

We present Olympus, a unified and modular framework for RL-based CC research. Olympus separates the main components of an RL-CC system into independently swappable modules: environment, state representation, action space, reward function, and learner. Any of those components can be changed between training runs without re-orchestrating the entire system. Olympus is designed to support both single-agent and multi-agent training under one orchestration model. A shared learner can consume experience from multiple parallel environment rollouts, allowing more flexibility than the current approaches used to train state-of-the-art RL-CC schemes. 

Beyond algorithmic modularity, Olympus separates policy training and evaluation from any single network execution backend. It can collect experience against a real transport stack, whether over a live network or within a controlled emulated setup\footnote{Our implementation uses Mininet, but other emulators can be integrated as discussed in Section~\ref{subsec:extensibility}.}. Olympus also supports simulation through RayNet~\cite{raynet}, a simulation-based RL-CC training framework for OMNeT++/INET. This allows policies and experimental configurations to move across different network environments without changing the surrounding learning infrastructure. We provide templates for every component of Olympus, so implementations of new environment types, states, actions, rewards and learners are straightforward.

As part of Olympus\footnote{The Olympus code, trained models, configuration files, and deployment service are available at \cite{olympus}.}, we provide a common deployment service that decouples policy inference from the traffic generator. Rather than relying on a dedicated C/C++ application to mediate between the kernel and a separate inference process, Olympus assigns live Linux sockets to RL agents that collect transport state, perform inference, and apply control actions directly. This allows any Olympus-trained policy to control traffic from unmodified applications. Importantly, deployment efficiency is handled by the framework rather than each individual CC scheme: the service batches inference across concurrent flows, substantially reducing the per-flow overhead that has limited prior RL-CC deployments. As shown in Section~\ref{sec:deployment}, new schemes therefore inherit a scalable deployment path without requiring researchers to engineer one themselves.

\begin{figure*}[t]
    \centering
    \includegraphics[width=\textwidth]{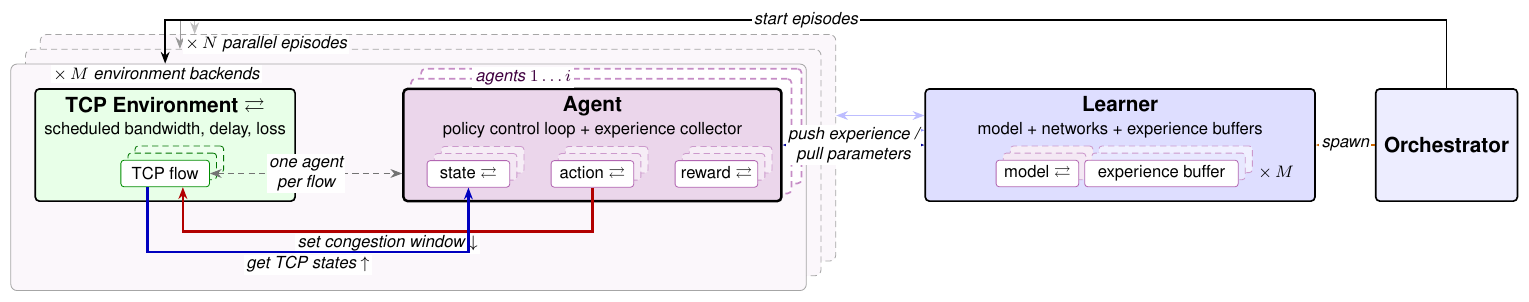}
    \caption{Olympus runtime architecture. The orchestrator launches a shared learner and $N$ parallel episodes across $M$ environment backends. Each flow is controlled by one agent, which exchanges state and actions with the environment, computes rewards, pushes experience to the learner, and retrieves updated model parameters.}
    \label{fig:architecture_high}
    \vspace{-0.3cm}
\end{figure*}
\vspace{-0.2cm}
\section{Olympus}
Olympus is a framework for training and evaluating RL-based CC in heterogeneous network environments. Its design is driven by two goals. First, Olympus decouples the learning stack from the underlying execution environment, whether simulated or real. This allows agents to train on simulated flows, real kernel TCP flows, or any mixture or sequence of the two within a single run, combining the speed and flexibility of simulation with the fidelity of a real transport stack. Second, Olympus decomposes an RL-CC scheme into independently swappable components, allowing the contribution of each design choice to be isolated rather than inherited as part of an inseparable implementation.

\subsection{Orchestrator} 
At the core of the architecture of Olympus, as seen in Figure \ref{fig:architecture_high}, there is a single orchestrator process that drives every training run. It starts off by launching one shared, long-lived learner process which holds the policy, the model parameters, the optimiser state, and the replay buffers, and performs all gradient updates using experience pushed by the agents. The orchestrator then brings up a set of parallel environment instances, allocated per environment type. A run may collect trajectories from different environment backends concurrently, with every instance pushing experience to the same learner. 

Each environment instance runs one TCP environment containing one or more flows, with one agent assigned to each flow, and executes episodes sequentially. For each episode, the orchestrator dequeues a specification from the shuffled pool of network configurations, configures the environment accordingly, and drives it through the common lifecycle interface.

The same orchestration model can also be used for offline experience generation. Olympus creates traces of the running approaches, RL-based or heuristic, effectively creating a reusable dataset of the generated trajectories. This allows data-driven approaches such as Sage~\cite{sage} to be trained, without a separate environment-generation pipeline or related offline-RL rate-control approaches such as Pioneer~\cite{lu2024pioneer}.

\subsection{Agent} 
The agent is the control process that runs the policy loop separately for each TCP flow. It processes the current state, applies the selected action, computes the reward label, and pushes the resulting trajectory to the learner. To support environment-dependent rewards, each agent also receives the episode specification used to configure the TCP environment, including the bottleneck bandwidth, base RTT, and link-change schedule. This allows the agent to incorporate ground-truth environment values when forming the reward as in \cite{astraea, sage}.

The agent structure supports both single-agent and multi-agent training. In the single-agent case, each agent pushes its flow's trajectory to the learner as an independent stream. In the multi-agent case, all agents within an environment instance use the same episode clock and align their monitoring time periods (MTPs), the fixed control intervals at which agents observe the network state and apply a new action, with it. Each transition is therefore tagged with the flow's identity and the shared timestamp of the MTP in which it was produced. Emulated environments derive this timestamp from elapsed wall-clock time, while simulated environments use the simulator's internal time.

A multi-agent learner then reassembles the joint experience by aligning transitions across flows on that shared tick, masking flows absent at a given step. This design moves cross-flow coordination out of the experience-collection path, allowing agents to operate asynchronously without elaborate inter-process communication or environment-level synchronisation. It also preserves a common collection interface across single-agent and multi-agent settings, with joint experience constructed only when required by the learner. This allows the same collection path to support independent single-agent learners, cooperative multi-agent formulations such as ~\cite{astraea}, and new approaches with varying numbers of active flows, without requiring environment-specific coordination logic.

\subsection{Environments} 
\begin{figure} 
    \centering
    \includegraphics[width=1\columnwidth]{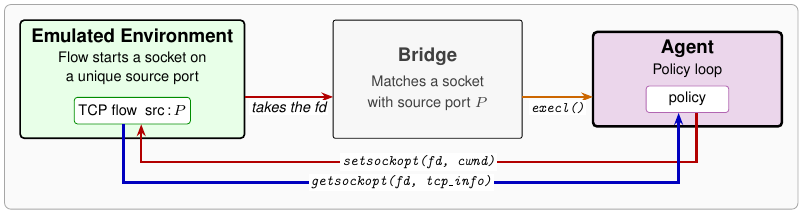} 
    \caption{Linux Kernel socket-to-agent assignment.}
    \label{fig:architecture_low} 
    \vspace{-0.3cm}
\end{figure}

The same agent implementation can operate across different environments, combining the fidelity of a real transport stack with the flexibility of simulation. All network backends implement a common lifecycle interface: \texttt{start}, \texttt{setup\_environment}, \texttt{start\_episode}, \texttt{wait}, and \texttt{stop}, plus an optional \texttt{change\_link} live update for emulated backends that run in real time. Their roles are straightforward: \texttt{start} and \texttt{stop} create and release backend resources, while \texttt{setup\_environment} configures the episode and its scheduled link changes. \texttt{start\_episode} launches the flows and returns immediately, and \texttt{wait} blocks until completion or reports failure. For real-time emulation, \texttt{change\_link} applies scheduled link updates.
This interface deliberately does not follow the reset/step convention of Gym-style RL APIs, which assumes the environment is agent-clocked and advances one step per action. Olympus environments are free-running, emulated episodes are real kernel TCP flows that cannot be suspended between decisions, and flows may join or leave mid-episode,  so neither a step boundary nor a fixed joint observation is well defined. To streamline backend integration, each environment is responsible for creating the agents and subsequently assigning them to the TCP sockets in the environment. This binding gives each agent access to the flow state and action required by its policy loop, as illustrated in Figure~\ref{fig:architecture_low}.

\begin{figure}
    \centering
    \includegraphics[width=1\columnwidth]{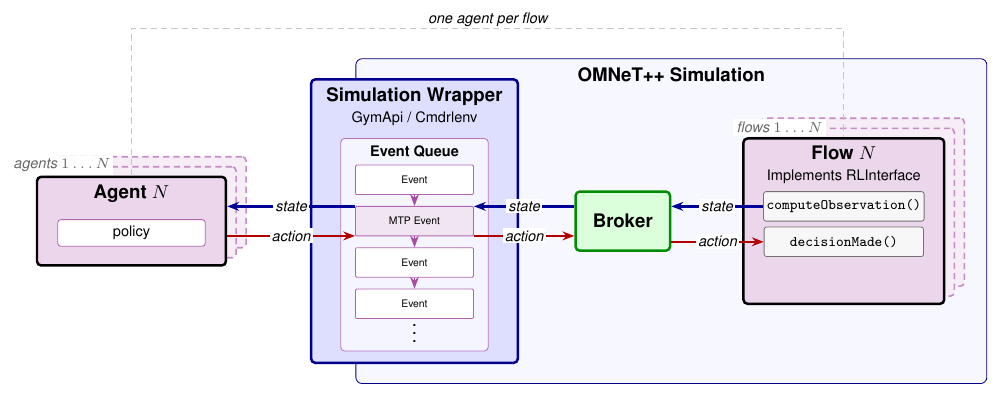} 
    \caption{Simulation architecture; RayNet's integration with Olympus agents and OMNeT++/INET.}
    \label{fig:architecture_sim} 
    \vspace{-0.4cm}
\end{figure}

\noindent\textbf{Linux kernel.} When operating against a real transport stack, each live kernel TCP socket must be assigned to an agent, as illustrated in Figure~\ref{fig:architecture_low}. Olympus establishes this association through the socket's file descriptor, which gives the agent direct access to the flow's transport state and CC interface. In our emulated episodes, Mininet~\cite{mininet} provides the network environment and iPerf3~\cite{iPerf} generates traffic. Each flow is assigned a known client source port using iPerf3's \texttt{--cport} option, allowing a thin custom bridge to locate the corresponding socket and pass its file descriptor to the agent. The agent then reads transport state and updates the congestion window through augmented \texttt{getsockopt} and \texttt{setsockopt} interfaces. Olympus places these calls directly within the agent's policy loop, rather than relying on a separate userspace traffic application to mediate between the socket and inference process, as in prior systems~\cite{astraea,sage,orca}. This control interface originates from DeepCC~\cite{deepcc} and underpins subsequent kernel-based learned CC schemes, including Orca~\cite{orca}, Sage~\cite{sage}, and Astraea~\cite{astraea}.

\noindent\textbf{OMNeT++/INET simulator.} For simulation episodes, we use OMNeT++/INET via a modified version of RayNet, depicted in Figure \ref{fig:architecture_sim}. Because simulated environments do not have kernel sockets, a custom bridge is instead responsible for facilitating communication between agents and their associated flows. A DeepCC component was developed to mirror its kernel counterpart, exposing each flow's congestion state and enforcing congestion window decisions. Every MTP, a batch of observations is collected from all DeepCC flows and event execution is temporarily paused. Observations are then passed to each flow's associated Olympus agent process, actions are obtained from the learned policy, and event execution resumes.

\subsection{Learner} 
The learner is a persistent process that maintains and updates the model parameters and training state throughout a run. It owns the policy and model parameters, the optimiser, and the replay buffers, performs gradient updates using agents' experience, and serves updated weights back to them. 

In Olympus, each algorithm consists of a three-part package: the agent, the learner, and the model definition they share. Several agents use recurrent policies and therefore maintain hidden state across control intervals. Consequently, the inference and training components must use identical model implementations so that updated parameters can be transferred and applied correctly. Adding an algorithm therefore means adding one such package. Currently, Olympus supports SAC, TD3 (both single and multi agent), DreamerV3, PPO. 

To provide greater environment flexibility, Olympus supports experience collection from heterogeneous backends, but differences in their execution rates introduce a data-balancing challenge. Emulated episodes have a fixed wall-clock duration determined by their configured runtime, whereas the wall-clock cost of simulated episodes depends on scenario complexity. In particular, high-bandwidth or high-RTT paths generate more packet events and therefore take longer to simulate than lower-BDP scenarios. Similar sampling imbalances have been observed in other RL domains~\cite{shashua2021simreal}. If all trajectories were merged into a single FIFO buffer, both backend speed and scenario complexity would shape the training distribution: faster backends would contribute disproportionately, while abundant low-BDP simulation experience could evict the less frequent high-BDP experience, biasing the policy towards smaller congestion windows. Olympus therefore maintains a separate replay buffer for each backend, allowing the simulation buffer to be further stratified by bandwidth-delay product. Incoming simulated transitions are assigned to BDP strata, and each mini-batch is sampled using a configured blend across backends and non-empty strata. This makes both the emulation-to-simulation ratio and the representation of different operating regimes explicit training parameters rather than artefacts of collection speed.

\begin{figure*}[t]
    \centering
    \includegraphics[width=\textwidth]{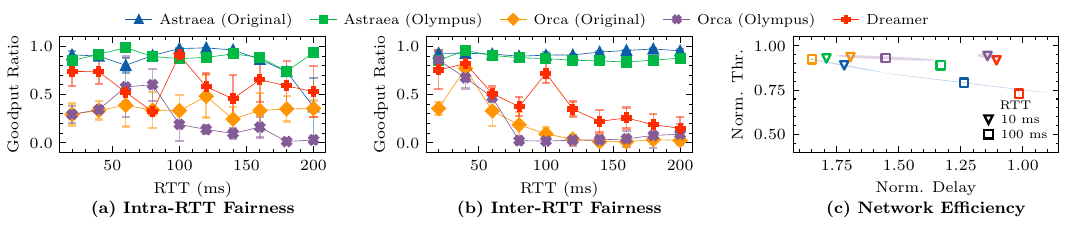}    
    \caption{Policy evaluation using real data transport stacks: (a) intra-RTT fairness between two flows with equal RTTs, (b) inter-RTT fairness with one flow fixed at $20\mathrm{ms}$ and the competing flow's RTT varied (as in x-axis), and (c) network efficiency for four concurrent flows sharing a bottleneck at 10 and 100\,ms base RTT. Fairness is reported as the goodput ratio, and efficiency as aggregate normalised throughput against normalised delay. Each experiment was repeated five times. Points (shapes in c) and error bars (ellipses in c) show the mean and variance across runs, respectively.}
    \label{fig:eval}
    \vspace{-0.3cm}
\end{figure*}
\vspace{-0.4cm}
\subsection{Modular State, Action, and Reward Components} 
Olympus decomposes an RL-CC scheme into five components: the \emph{learner}, containing the learning algorithm, the \emph{states} (observation representation), the \emph{reward}, the \emph{action} (the mapping from policy output to a congestion window update), and the \emph{environment} (network backend and traffic workload). 

A \emph{state} module turns the raw socket observations collected by the agent from the DeepCC (a similar component is mirrored in our simulations) module into the observation the policy consumes. The raw socket values have to be post-processed, and this step is where representational choices live. A module may filter noisy inputs, for instance smoothing RTT estimates with a Kalman filter as in \cite{leocc}, or enlarging the observation by aggregating the same signal over several time horizons as in \cite{sage}.

An \emph{action} module maps the policy's output to a congestion-window update, so swapping it changes the actuation style without touching the learner. Olympus offers multiple options including: a multiplicative update that scales the current window by a policy-chosen factor, small Astraea-style relative adjustments~\cite{astraea}, and an additive update that adds or subtracts a policy-chosen number of packets.

A \emph{reward} module computes the per-step learning signal. Because the orchestrator forwards each agent the specification of the environment it is acting in (e.g. the bottleneck bandwidth or the base RTT), a reward may be computed using the ground truth of the environment the flow is traversing.

Each component is a self-contained module selected \emph{by name} in a single configuration file and resolved through a small import registry at launch time. This means that adding a component involves adding a file, not editing core framework code. A training run effectively becomes a point in the cross-product of $\textit{algorithm} \times \textit{state} \times \textit{reward} \times \textit{action} \times \textit{environment}$. This architecture enables efficient investigation of how the RL formulation affects CC performance, and supports reproducible experimentation. By contrast, schemes such as Orca and Astraea package their state representations, rewards, actuation mechanisms, and learners into tightly coupled formulations, making it difficult to determine whether observed performance differences arise from the learning algorithm or another component of the design.

\subsection{Implementation and Extensibility}
\label{subsec:extensibility}
Olympus is implemented entirely in Python and provides templates for every modular component, including environments, learners, agents, models, states, actions, and rewards. These are accompanied by structured documentation describing each interface, its expected inputs and outputs, and representative implementations. Our current learners are implemented using PyTorch, but Olympus does not require PyTorch. Algorithm-specific RL logic is confined to the agent--learner bundle, so new learners may use alternative implementations without modifying the surrounding framework.

Olympus is also not tied to the environment backends used in our implementation. Other emulators, such as Mahimahi~\cite{mahimahi} or LeoReplayer~\cite{leocc}, could be integrated by implementing the common environment lifecycle interface and reusing the socket-to-agent architecture in Figure~\ref{fig:architecture_low}. Similarly, an ns-3~\cite{ns3} backend would require a wrapper following Figure~\ref{fig:architecture_sim} that exposes flow observations and actions while implementing the same lifecycle interface. In either case, the agent and learner formulation remains unchanged.

The architecture can also be extended beyond TCP. Supporting QUIC would require a transport-specific harness that associates each agent with a QUIC connection, exposes the required transport state, and applies its control decisions. Once provided, QUIC flows could reuse the same orchestration, learning, and experience-collection infrastructure.
\begin{figure*}[t]
    \centering
    \includegraphics[width=\textwidth]{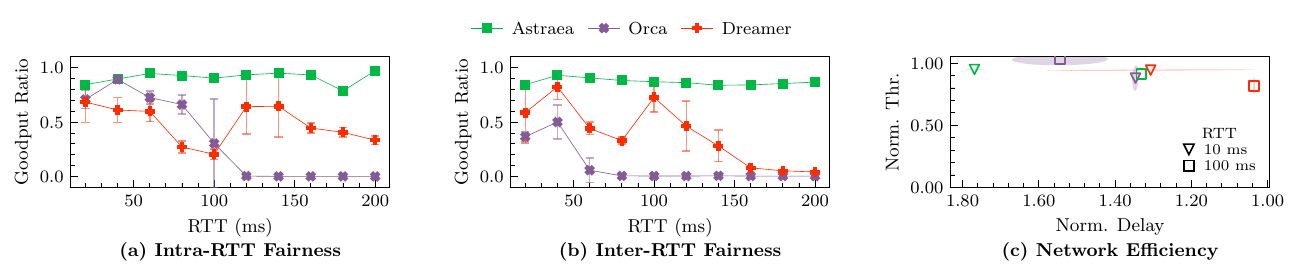}
    \caption{OMNeT++/INET evaluation of policies trained on the real network stack. (a), (b) and (c) as in Figure~\ref{fig:eval}.}
    \label{fig:eval_simulation}
    \vspace{-0.5cm}
\end{figure*}
\section{Experimental Evaluation}
This section demonstrates the training flexibility enabled by Olympus. We first use its common infrastructure to reproduce two substantially different RL-based CC formulations and to implement a new model-based scheme. We then evaluate three workflows that are difficult to realise within existing bespoke training systems: combining experience from simulation and emulation, continuing a single training run across these backends, and adapting a policy online through continual learning.

\subsection{Implementation flexibility and fidelity}
\label{subsec:case_study}
We use Olympus to implement Orca~\cite{orca} and Astraea~\cite{astraea}, faithfully capturing Orca's single-agent hybrid formulation, in which learned multiplicative window updates operate alongside per-ACK kernel behaviour, and Astraea's cooperative multi-agent formulation with its multi-objective reward over throughput, latency, loss, fairness, and stability. To establish that Olympus is not tied to existing formulations, we also implement a clean-slate, Sage-inspired~\cite{sage} DreamerV3 scheme~\cite{dreamerv3}, introducing a substantially different model-based learning paradigm. Each scheme requires only an algorithm-specific actor--learner bundle and its state, action, and reward modules, while Olympus supplies the surrounding orchestration and environment integration. For example, whereas the original Orca framework comprises approximately $2866$ lines of scheme-specific and supporting infrastructure, its Olympus implementation requires $1554$ lines across $6$ modules. Together, these implementations span single-agent and multi-agent operation, hybrid and clean-slate designs, and model-free and model-based RL.

We compare Olympus-trained policies with the original implementations of Orca and Astraea in emulated experiments, following the methodology in \cite{ifip2026}. We evaluate our schemes on two-flow fairness (both intra- and inter-RTT) and network efficiency. The efficiency experiment uses four concurrent flows sharing a bottleneck and we report their aggregate normalised throughput against normalised delay.

Astraea's strong fairness properties are faithfully recovered by the Olympus reproduction. In both the intra-RTT (Figure~\ref{fig:eval}a) and inter-RTT (Figure~\ref{fig:eval}b) experiments, the original and reproduced schemes maintain goodput ratios close to one, indicating that competing flows receive approximately equal shares of the bottleneck across the evaluated RTT range. Their efficiency is also closely matched, with similar aggregate normalised throughput and normalised delay at both evaluated RTTs. Orca's poor fairness properties, both intra-RTT and inter-RTT, are similarly preserved when reproduced within the Olympus framework. In terms of efficiency, we see that the Olympus reproduction achieves slightly better efficiency, with a much lower average normalised delay.

Despite implementation differences, the Olympus reproductions closely match the original schemes. Astraea was reconstructed from its published description, and both schemes were reimplemented using independently recreated training environments, deployment infrastructure, and learners. Even so, both reproductions recover the original fairness, stability, and throughput-delay behaviour, demonstrating that Olympus preserves their defining properties.

To assess the fidelity of the simulation backend, we repeat the preceding fairness and efficiency experiments in Olympus' OMNeT++/INET backend using policies trained against the real transport stack. Each experiment is repeated across five independent OMNeT++ seeds, which control simulator-level randomness, while the topology, link conditions, traffic configuration, and policy parameters remain fixed. Reported points show the mean across runs, with error bars denoting one standard deviation. The behaviour of the three policies is largely preserved, as seen in Figure~\ref{fig:eval_simulation}: Astraea continues to provide near-equal sharing in both fairness experiments, Orca remains strongly unfair as RTT increases, and Dreamer again exhibits intermediate and more variable behaviour. The policies also occupy broadly similar regions of the throughput--delay space to those observed in Mininet, indicating that the simulator reproduces their defining characteristics with sufficient fidelity despite differences in the exact measurements. For brevity and to preserve the clarity of the figures, we omit the additional combinations in which policies are trained in simulation and subsequently evaluated either in simulation or against the real transport stack. We note that Olympus supports both workflows directly through the same training and deployment interfaces.

\begin{figure} 
    \centering
    \includegraphics[width=1\columnwidth]{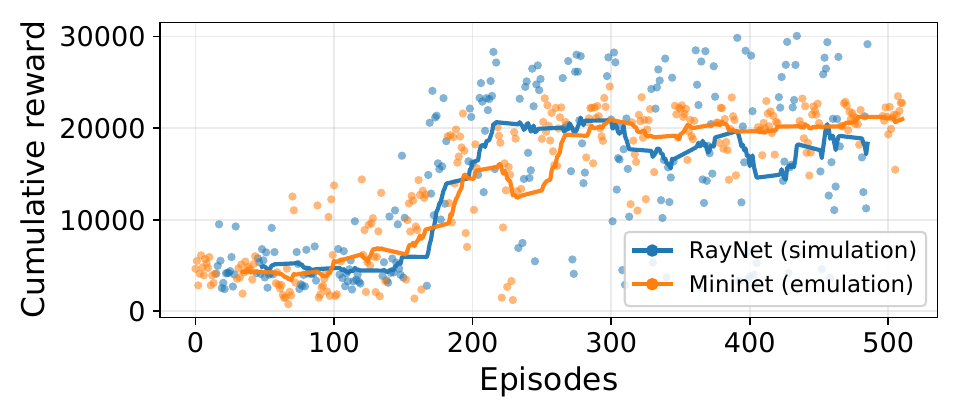} 
    \caption{Cumulative reward in mixed-backend training. Points are per-episode rewards, solid lines are moving averages.}
    \label{fig:experience_mixing} 
    \vspace{-0.5cm}
\end{figure}

\subsection{Experience mixing}
Olympus' environment abstraction allows parts of the training workload to be offloaded to simulation while the remainder continues to use a real-stack environment. This is useful whenever some training scenarios do not require the full fidelity or real-time execution cost of emulation. For example, complex mobility dynamics such as those found in low-earth-orbit satellite networks can be modelled efficiently in a discrete-event simulator~\cite{valentine_developing_2021, hypatia_experiments}, while emulation can be reserved for scenarios where realistic kernel, protocol-stack, or application behaviour is important. More generally, simulation can be used as a cheaper source of experience for portions of the training distribution that can be represented adequately by a lower-fidelity environment.

Because both backends expose the same agent interface, simulated and emulated experience can contribute concurrently to the same learner. We demonstrate this by training the DreamerV3 scheme while offloading half of its low-bandwidth experience to the RayNet simulation backend, with the remaining experience collected through Mininet. Figure~\ref{fig:experience_mixing} shows the cumulative reward obtained by episodes generated by each backend during the same training run. Individual points represent per-episode rewards, while the solid lines show moving averages. Performance improves across both environments as training progresses, demonstrating that Olympus can seamlessly combine experience generated at different levels of execution fidelity within a single training
process.

\begin{figure} 
    \centering
    \includegraphics[width=1\columnwidth]{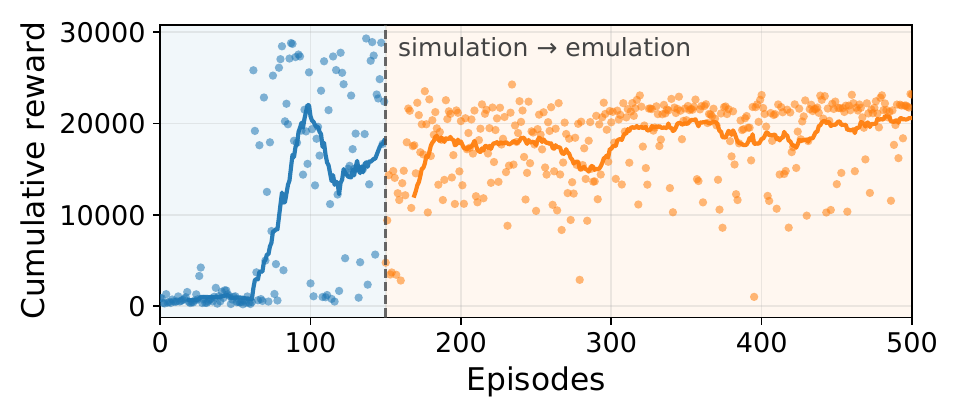} 
    \caption{Cumulative reward per episode during continuous DreamerV3 training from simulation to emulation. Points show individual episodes, solid lines show the moving average, and the dashed line marks the backend transition.} 
    \label{fig:cross} 
    \vspace{-0.4cm}
\end{figure}

\begin{figure*}[t]
    \centering
    \includegraphics[width=\textwidth]{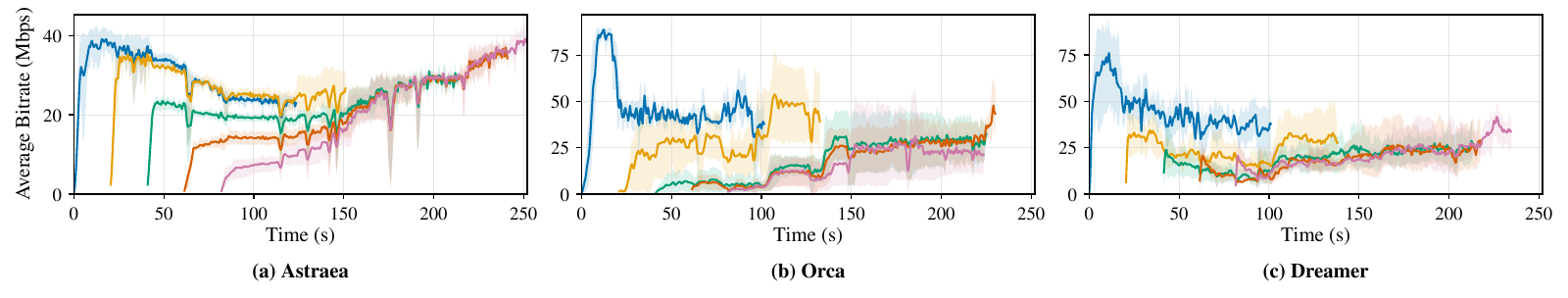}
    \caption{Bitrate evolution of five staggered 4K video streams over a $100\,\mathrm{Mbps}$ broadband Internet link, averaged across five runs. Solid lines show the mean bitrate of each stream, and shaded regions show variability across runs.}
    \label{fig:jf_}
    \vspace{-0.3cm}
\end{figure*}

\begin{figure} 
    \centering 
    \includegraphics[width=0.9\columnwidth]{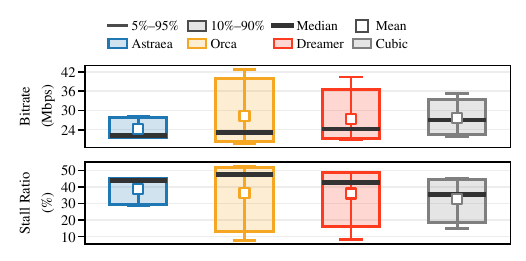} 
    \caption{Bitrate and stall ratio of five staggered 4K streams over a $100\,\mathrm{Mbps}$ broadband link.}
    \label{fig:jf_2} 
    \vspace{-0.4cm}
\end{figure}

\subsection{Cross-Environment Training and Refinement}
Simulation provides a safe environment in which a policy can initially explore without affecting a live or otherwise sensitive system\cite{shashua2021simreal, zhao2020simtoreal}. This is particularly important early in training, when exploratory actions may produce unstable or aggressive sending behaviour. For example, deploying Olympus on a production network would require the agent to avoid unrestricted online exploration, since unsafe actions could disrupt active traffic. Similar sim-to-lab-to-real workflows first train a policy in simulation before refining it in a higher-fidelity environment, where safety mechanisms can constrain exploration and account for the reality gap prior to real-world deployment~\cite{hsu2023simtolabtoreal}. Once a predefined safety criterion has been reached, Olympus can transition the same training run from simulation to emulation while preserving the policy, replay state, and learner parameters. This also provides an implicit validation step, since a policy that performs well in simulation may be exploiting inaccuracies in the simulated network stack or abstractions of the discrete-event model. 
\begin{figure} 
    \centering
    \includegraphics[width=1\columnwidth]{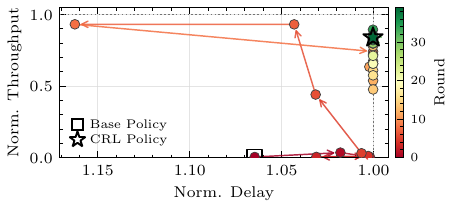} 
    \caption{Continual adaptation on an out-of-distribution path.}
    \label{fig:continual-rl} 
    \vspace{-0.6cm}
\end{figure}
This capability is showcased in Figure~\ref{fig:cross}. We train the Dreamer model described in Section~\ref{subsec:case_study} using Olympus' simulation backend for 150 episodes, using the accumulation of sufficient world-model experience to produce useful imagined trajectories as a practical safety criterion before transition; training then continues on the Linux stack backend for the remaining 350 episodes.
The agent is therefore trained in simulation until its world model has accumulated enough experience to produce useful imagined trajectories, after which training continues directly in emulation without restarting from a separate checkpoint. Figure~\ref{fig:cross} shows this transition, with simulated episodes in blue and emulated episodes in orange. We find that the maximum reward is higher in simulation because the MTP is fixed at exactly $20\mathrm{ms}$, whereas state collection, processing, and system overhead extend the effective control interval in emulation.

\begin{figure*}[t]
    \centering
    \includegraphics[width=\textwidth]{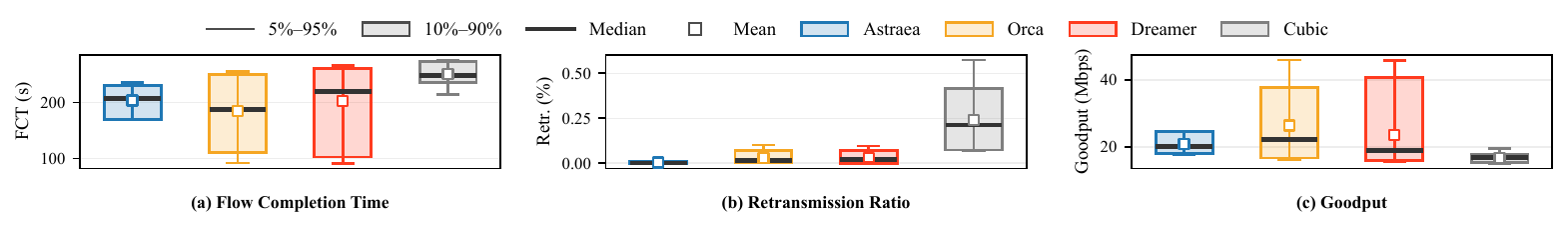}
    \caption{Flow completion time, retransmission ratio, and goodput for five staggered $500\,\mathrm{MiB}$ file transfers over a $100\,\mathrm{Mbps}$ broadband Internet link, averaged across five runs. Boxes show the 10th--90th percentiles, whiskers the 5th--95th percentiles, horizontal lines the median, and squares the mean.}
    \label{fig:file_size}
    \vspace{-0.4cm}
\end{figure*}

\subsection{Continual RL}
Continual RL treats learning as a continuous adaptation process rather than one that terminates once a fixed policy has been obtained~\cite{abel2023definition}. Despite its relevance to networking, this paradigm has received comparatively little attention in RL-based CC. This formulation is well suited to CC, since the traffic mix, path characteristics, and workloads encountered by a deployed agent may continue to change beyond the conditions for which it was originally trained. Recent work has shown that the QoE-optimal CC operating point can shift even within a single session, motivating mechanisms that continually adapt as network conditions evolve~\cite{shen2026mortise}. While Mortise~\cite{shen2026mortise} addresses this through rapid control-theoretic parameter adjustment, Olympus provides the infrastructure needed to explore continual adaptation directly through RL.

Olympus enables the continual adaptation paradigm by allowing the learner to remain active alongside the deployment service. Active flows continue to generate experience, while updated policy parameters are returned to the inference agents, as during training. We realise this capability by incorporating continual-RL mechanisms from prior work into a soft actor-critic (SAC) learner~\cite{sac}. SAC is a natural fit for online adaptation because its stochastic policy maintains exploration as learning continues. The learner mixes newly collected deployment experience with retained pre-training experience to mitigate catastrophic forgetting~\cite{julian2021never,rolnick2019experience}, and applies policy distillation against a retained base policy to limit harmful policy drift~\cite{rusu2015policy}.

We showcase this capability by first training a well-performing SAC policy over a deliberately narrow parameter space, with bandwidths of $1$--$40\,\mathrm{Mbps}$ and base-RTTs of $1$--$30\,\mathrm{ms}$. We then deploy it on a $100\,\mathrm{Mbps}$, $100\,\mathrm{ms}$ path, placing the policy well outside its training distribution. Continual adaptation is performed through the Olympus inference service in Mininet over 40 rounds, with five parallel environments each contributing one single-flow episode per round. This experiment is intentionally simple as its purpose is to demonstrate Olympus’s support for continual adaptation during deployment, rather than to propose a fully developed continual-RL method in its own right. 

Figure~\ref{fig:continual-rl} traces the policy's behaviour throughout adaptation. The base policy initially performs poorly because its deliberately restricted training distribution led it to learn congestion windows suited to substantially smaller bandwidth-delay products. On the deployment path, these windows are too small to keep the link fully utilised, while the resulting delay inflation is an artefact of operating with very few packets in flight. As deployment experience accumulates, the learner progressively selects larger and more appropriate windows, moving the policy towards the high-throughput, low-delay region. The later rounds cluster near unit normalised delay with substantially improved throughput, showing that the policy adapts to the previously unseen path.

\section{Real-world Deployment}
\label{sec:deployment}
Here, we evaluate the trained policies using real application workloads, as a showcase of deployment capability rather than an exhaustive application-level evaluation. Prior RL-based CC schemes report meaningful transport-level gains, but their effect on application behaviour has received comparatively little attention. The deployment service retains Olympus's per-flow policy loop, but replaces the training orchestrator with a flow-discovery mechanism. It identifies sockets configured to use a designated kernel CC module, associates each flow with an agent, and allows that agent to read transport state and apply policy actions directly, following the same control path used during training.

\noindent\textbf{Video Streaming.} We evaluate Olympus-trained schemes using the off-the-shelf Jellyfin~\cite{jellyfin} media server and unmodified clients, with the server delivering high-bitrate video to remote clients over wired broadband Internet using the selected CC scheme on each server-side TCP connection. We launch five 100-second video streams, each encoded at $40\,\mathrm{Mbit/s}$, over a $100\,\mathrm{Mbit/s}$ broadband link, staggering their start times by 20 seconds. The aggregate offered load therefore reaches $200\,\mathrm{Mbit/s}$, placing the concurrent flows under heavy congestion as their number increases and then decreases over the course of the experiment. Clients record the bitrate and stall ratio (fraction of playback time spent stalled), allowing us to assess transport-level gains translated to improved playback quality under both single- and concurrent-stream workloads.

In Figure~\ref{fig:jf_}, the solid lines denote the average bitrate of each flow across runs. A key finding is that Astraea's behaviour does not transfer exactly from controlled experiments to real application traffic. Although concurrent streams generally receive similar rates and exhibit little oscillation, their allocations are less exact than those reported in~\cite{astraea}, and Astraea responds conservatively to stream arrivals and departures, often leaving capacity unused during workload transitions. Its comparatively tight bitrate and stall-ratio distributions in Figure~\ref{fig:jf_2} reflect consistency, but also reveal limited responsiveness. By allowing the same policy to operate directly with unmodified Jellyfin traffic, Olympus exposes application-level characteristics that are difficult to observe within the original synthetic evaluation harness. Orca exhibits substantially wider variation across streams, with some flows achieving high bitrate and low stalling, while others perform considerably worse. Dreamer provides an intermediate result, achieving reasonable application performance but with greater variance and oscillation than Astraea.

\noindent\textbf{File Transfer.} We evaluate bulk-transfer performance by downloading $500\,\mathrm{MiB}$ files from a Linux sender to a Windows receiver over a broadband connection. For each congestion-control scheme, we launch five overlapping \texttt{curl} transfers, staggered by $5\,\mathrm{s}$, and repeat the experiment five times. We report flow completion time (FCT), application-level goodput, and TCP retransmission ratio. Results are aggregated across all completed transfers; boxes show the 10th--90th percentiles, whiskers the 5th--95th percentiles, horizontal lines the median, and squares the mean.

Astraea provides the most consistent bulk-transfer performance, with tightly clustered completion times and goodput across flows, as shown in Figure~\ref{fig:file_size}(a) and (c), while maintaining negligible retransmissions in Figure~\ref{fig:file_size}(b). This consistency comes at the cost of somewhat longer completion times and lower peak goodput. Orca achieves shorter completion times and higher goodput for some transfers, but its wider distributions indicate substantially less even performance across concurrent flows and a higher retransmission rate. Dreamer exhibits similarly high variance, occasionally attaining high goodput but producing less consistent completion times and retransmission behaviour than Astraea.

\begin{figure} 
    \centering 
    \includegraphics[width=0.9\columnwidth]{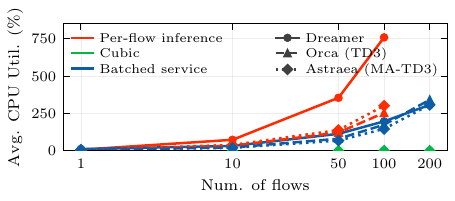} 
    \caption{Average CPU utilisation for per-flow and batched inference across Dreamer, Orca, and Astraea, with Cubic as a baseline.}
    \label{fig:inference_scalability} 
    \vspace{-0.3cm}
\end{figure}

\noindent\textbf{Scalability.}
The deployment service must remain practical as the number of simultaneously controlled flows increases. We therefore measure CPU utilisation on a 48-core CPU as concurrency grows for Dreamer, Orca, and Astraea, comparing independent per-flow inference with Olympus' batched inference service. As shown in Figure~\ref{fig:inference_scalability}, per-flow inference becomes increasingly expensive with concurrency, particularly for the more computationally intensive Dreamer model. In contrast, batching observations from concurrent flows into shared model evaluations substantially amortises this cost across all three schemes, allowing the same service to scale to much larger numbers of flows. This is particularly relevant because Astraea identifies Orca's inference overhead as a limitation ~\cite{astraea}. Olympus addresses this at the framework level: new RL-based CC schemes inherit a scalable batched deployment path rather than requiring scheme-specific optimisation of inference. Cubic retains substantially lower CPU overhead, as its control logic executes directly in the kernel.
\section{Related Work}
\label{related_work}
Several RL-based CC schemes provide substantial training and deployment infrastructure, but these systems are typically built around a single bespoke algorithm rather than exposed as reusable frameworks. To our knowledge, no existing framework matches Olympus in jointly supporting interchangeable learners, environments, agent formulations, and deployment paths within a single system.

\noindent\textbf{Training and deployment frameworks.} Orca~\cite{orca} trains against real transport stacks using trace-driven Mahimahi environments and deploys its policy through a custom traffic generator. Its infrastructure forms the basis for schemes such as Sage and Astraea~\cite{sage,astraea}. Although this provides kernel-level realism, the framework remains closely coupled to Orca's single-agent formulation, learner, and deployment path. Eagle~\cite{eagle}, Jury~\cite{jury}, and Mutant~\cite{mutant} similarly employ infrastructure specific to their respective formulations. Several approaches, including Astraea, Jury, and Eagle, do not make their training frameworks publicly available, limiting their reuse for reproduction or subsequent research. These frameworks also remain centred on single-agent training. Astraea~\cite{astraea} extends this line of work to multi-agent RL-CC through a dedicated multi-flow emulation environment. However, its training environment and learner are not publicly available for reuse by the community, requiring subsequent work to reconstruct the infrastructure needed to reproduce or extend its training methodology.

PCC-RL~\cite{aurora} is a simulation-based framework developed specifically for Aurora. It exposes a Gym environment in which the policy adjusts the sending rate once per MTP using recent throughput, latency, and loss measurements, with a linear utility serving as the reward. Experience is generated by a minimal packet-level discrete-event simulator that resamples the link conditions at the beginning of each episode. The framework uses proximal policy optimisation (PPO), and the resulting policy is deployed through a custom UDT user-space application. The close coupling between the simulator, PPO training loop, and Aurora policy makes PCC-RL difficult to extend beyond its original formulation. Supporting an off-policy learner, for example, would require introducing replay-buffer management and reworking the interaction between experience collection and policy updates. Its deployment path is similarly tied to the custom UDT application and does not support inference for unmodified real-world applications. 

\noindent\textbf{Simulation-based frameworks.} Frameworks such as ns3-gym and ns3-ai expose interfaces between RL libraries and the ns-3 network simulator, allowing network simulations to be controlled through Gym-style APIs or shared-memory communication~\cite{ns3gym,ns3ai}. These systems make a mature network simulator accessible to RL algorithms, but remain general simulator integrations rather than end-to-end RL-CC frameworks. In particular, they do not provide a common path from simulated training to deployment or experience collection from real applications. RayNet~\cite{raynet} provides a more complete reusable platform for applying RL to OMNeT++/INET simulations. It exposes a Gym-like interface and can use INET's configurable links, routers, hosts, and transport implementations. Its integration with Ray and RLlib provides parallel environment execution and several interchangeable learners. RayNet also supports multi-agent environments in which agents may register dynamically and act at independent intervals, therefore offering considerably greater learner and multi-agent flexibility than Orca or PCC-RL. However, its environment and policy execution remain within the boundaries of OMNeT++/INET. Like ns-3-based RL interfaces, RayNet provides a capable simulation environment but no direct path for deploying the resulting policies outside the simulator.

\section{Conclusion}
\label{conclusion}
We presented Olympus, a modular framework for developing, training, evaluating, and deploying RL-based congestion control. Olympus reproduces the defining behaviour of Orca and Astraea while supporting a substantially different DreamerV3 controller, spanning single- and multi-agent, model-free and model-based formulations. Policies trained on the real transport stack retain their characteristic behaviour in OMNeT++/INET, while Olympus also enables mixed simulation--emulation training, continuous cross-environment refinement, and the continual RL paradigm. Real application experiments further expose policy behaviours that are less apparent in synthetic benchmarks. Finally, Olympus provides an integrated, optimised inference service, giving new RL-CC schemes an efficient deployment path for unmodified applications without scheme-specific inference engineering. Together, these results show that Olympus preserves existing RL-CC behaviour while simplifying the path from experimentation to deployment.

\bibliographystyle{IEEEtran}
\bibliography{references}

\end{document}